\documentclass[12pt,letterpaper]{article}
\usepackage[english]{babel}
\usepackage[T1]{fontenc}
\usepackage[utf8]{inputenc}
\usepackage{mathptmx}
\usepackage[margin=1in]{geometry}
\usepackage{setspace}
\usepackage{ragged2e}
\usepackage{amsmath,amssymb,booktabs,tabularx,array,graphicx}
\usepackage{placeins}
\usepackage{needspace}
\usepackage[round,authoryear]{natbib}
\setcitestyle{aysep={}}
\usepackage[dvipsnames]{xcolor}
\usepackage{tikz}
\usetikzlibrary{arrows.meta,positioning}
\usepackage{pgfplots}
\usepgfplotslibrary{groupplots}
\pgfplotsset{compat=1.18}
\usepackage[hidelinks]{hyperref}
\usepackage{url}
\hypersetup{pdftitle={Auditing the Validity of LLM-Generated Survey Responses},pdfauthor={Paul Leger; Agustin Olivares; Daniel San Martin; Dayana Jaque-Silva}}
\newcolumntype{Y}{>{\raggedright\arraybackslash}X}
\newcommand{\alttext}[1]{\par\smallskip{\small\raggedright\noindent Alt text: #1\par}}
\title{Auditing the Validity of LLM-Generated Survey Responses: An Exploratory Evaluation of Nonresponse, Respondent Linkage, and Calibration}
\author{Paul Leger \and Agust\'in Olivares \and Daniel San Mart\'in \and Dayana Jaque-Silva \\[0.5em] \small Escuela de Ingenier\'ia, Universidad Cat\'olica del Norte, Chile}
\date{}
\begin{document}
\doublespacing
\RaggedRight
\setlength{\parindent}{1.5em}
\maketitle
\vspace{-3em}
\section*{Abstract}
Large language models (LLMs) are increasingly proposed to generate survey answers for respondents whose answers are missing. Agreement between generated and observed answer distributions is often taken as evidence that such answers are usable, yet matching margins can coexist with distorted relationships between respondent characteristics and opinions. We propose an audit protocol, implemented in open-source software, that complements aggregate fidelity with four checks: inspection of response codes, reassignment of measured values among demographically comparable respondents, comparison with supervised known-item baselines, and diversity across repeated outputs. We applied it to profiles built from two probability surveys, CEP 91, a Chilean face-to-face survey, and the 2024 US General Social Survey (GSS), using three LLMs (GPT-6 Luna, GPT-6.1 Sol, and GPT-6 Astra). In the CEP benchmark, adding measured values reduced Luna's mean weighted total variation (TV) from 0.9795 to 0.8384, still a large distributional error, and reassigned values performed similarly. Under the original prompt, Sol and Astra returned only nonresponse codes. A revised prompt removed synthetic nonresponse in all three models, also where human respondents used those codes, without establishing a consistent advantage for correctly linked values. On four selected GSS items and 24 development profiles, own values modestly improved TV over reassignment, but every linkage sensitivity interval included zero. Prompts supplying training margins produced concentrated responses and did not approach a supervised multinomial baseline. Conventional hot-deck and multiple imputation, added as post hoc comparators, reached TV between 0.07 and 0.19 and reproduced human nonresponse rates. These exploratory findings show that a smaller aggregate error does not establish valid respondent-level simulation, and that synthetic answers should be evaluated against response behavior, respondent linkage, and established imputation baselines.

\section*{Statement of Significance}
Survey researchers are being offered artificial intelligence tools that generate answers on behalf of real or hypothetical respondents. Such answers are usually judged by whether their overall percentages resemble those of a human survey. This study shows why that check is not enough. Using two national probability surveys from Chile and the United States and three recent language models, we found that generated answers could move closer to human percentages while choosing "don't know" far more or far less often than people did, while giving nearly identical answers on repeated requests, and without showing that a respondent's own reported values mattered more than values borrowed from a similar person. None of the tested configurations approached a conventional statistical model trained on survey data. We describe a practical audit, with open software, that survey practitioners can apply before generated answers are used to fill gaps in survey data or to study relationships between opinions and personal characteristics.

\section{INTRODUCTION}\label{sec:introduction}
Survey practice has long filled missing answers with model-based predictions: imputation for item nonresponse and, more ambitiously, prediction of answers for respondents who were never asked. Large language models (LLMs) have revived this idea as \emph{synthetic surveys}, which predict missing opinions of new respondents on known questions from demographics and measured values \citep{argyle2023,bisbee2024,kim2024}. Because LLMs follow natural-language prompts \citep{brown2020,openai2023gpt4}, a respondent profile and a questionnaire item are enough to produce an answer, and early studies reported answer distributions close to those of human samples \citep{argyle2023,santurkar2023}.

Later work has qualified this promise. Generated answers can match human distributions while misrepresenting relationships between variables \citep{bisbee2024}, carry large question-specific biases \citep{boelaert2025}, respond differently from humans to wording changes \citep{tjuatja2024}, and fall short of established multiple-imputation methods \citep{holtdirk2026}. In Chile, synthetic answers benchmarked against a face-to-face probability survey agreed well on trust items but varied substantially across items \citep{gonzalezbustamante2025}, and a large replication of panel waves concluded that synthetic respondents cannot stand in for human survey-takers \citep{pew2026}. Recent preprints show that matched marginals can coexist with collapsed response support and with human respondents that no synthetic respondent resembles \citep{doudkin2026,kumagae2026}, and organize such failures in a total simulated survey error framework \citep{sen2026}. A review of synthetic audiences adds prompt sensitivity and anthropomorphism to these concerns \citep{lappas2026}. Related studies examine cultural, self-report, value, and persona conditioning \citep{tao2024,liu2025,park2026,abels2026,greco2026,tan2026}, open-ended opinions \citep{ma2025}, fairness across groups and countries \citep{abeliuk2026}, rectification with limited human data \citep{krsteski2026}, and forecasts of experimental effects \citep{ashokkumar2026}.

These studies establish that aggregate agreement does not imply respondent-level validity. What survey practitioners still lack is a set of checks that locates where it fails. Matching margins may hide changed abstention, concentrated answers, or access to human aggregates. They may also hide whether respondent information is used at all. Here, a \emph{value bundle} supplies a respondent's measured value answers to predict other answers; if individual linkage matters, correct bundles should outperform bundles reassigned among comparable respondents.

The closest precedents combine individual values with held-out items, several countries and models, and diversity calibration \citep{abels2026}, or correct model answers with limited human labels \citep{krsteski2026}. Our contribution is narrower and closer to survey practice. We test linkage directly by reassigning value bundles, separate individual values from group-level value distributions, keep nonresponse codes as distinct outcomes, and compare generated answers with the imputation methods survey organizations already use. We use two surveys that differ in country, language, mode, and the presentation of nonresponse options, a face-to-face Chilean survey and a multimode US survey, not to identify cultural effects but to see whether the same failures appear under different instruments.

\Needspace{15\baselineskip}
Consider a hypothetical survey of 12 people about social rules and school admission (Figure~\ref{fig:illustrative-example}). Six agree that rules should generally be followed; six disagree. Five in the first group support exam admission, versus one in the second. Swapping answer patterns preserves totals but reverses the value--opinion association and moves uncertainty to the wrong group. A study could therefore reach the opposite conclusion despite correct percentages.
\begin{figure}[t]
\centering
\resizebox{\linewidth}{!}{
\begin{tikzpicture}[x=1mm,y=1mm,
  answer/.style={draw=black!65,minimum width=6mm,minimum height=6mm,
    inner sep=0pt,font=\scriptsize\sffamily},
  head/.style={font=\small\sffamily\bfseries,align=center},
  note/.style={font=\renewcommand{\baselinestretch}{1}\scriptsize\sffamily,align=center}]
  \node[head] at (79,77) {Question 1 --- Measured value (context)};
  \node[font=\small\sffamily] at (79,71)
    {Should social rules generally be followed?};
  \node[head] at (79,61) {Question 2 --- Opinion to predict};
  \node[font=\small\sffamily] at (79,55)
    {Should public schools admit students through an exam?};
  \fill[black!8] (0,37) rectangle (158,48);
  \draw[black!50] (0,-3) rectangle (158,48);
  \draw[black!40] (51,-3) -- (51,48);
  \draw[black!40] (104,-3) -- (104,48);
  \draw[black!35] (0,20) -- (158,20);
  \draw[black!35] (0,7) -- (158,7);
  \node[note,font=\scriptsize\sffamily\bfseries] at (25.5,42.5) {Answer to Question 1};
  \node[note,font=\scriptsize\sffamily\bfseries] at (77.5,42.5) {Human answers to Question 2};
  \node[note,font=\scriptsize\sffamily\bfseries] at (131,42.5) {Synthetic answers to Question 2};
  \node[note,text width=47mm] at (25.5,29)
    {Agree: rules should generally\\be followed\\\textbf{6 people}};
  \node[note,text width=47mm] at (25.5,13.5)
    {Disagree: rules should generally\\be followed\\\textbf{6 people}};
  \foreach \v [count=\i from 0] in {Y,Y,Y,Y,Y,N}
    \node[answer,fill=black!12] at ({59+7.3*\i},29) {\v};
  \foreach \v [count=\i from 0] in {Y,N,N,N,?,?}
    \node[answer,fill=black!12] at ({59+7.3*\i},13.5) {\v};
  \foreach \v [count=\i from 0] in {Y,N,N,N,?,?}
    \node[answer,fill=black!12] at ({112+7.3*\i},29) {\v};
  \foreach \v [count=\i from 0] in {Y,Y,Y,Y,Y,N}
    \node[answer,fill=black!12] at ({112+7.3*\i},13.5) {\v};
  \node[note,font=\scriptsize\sffamily\bfseries] at (25.5,2) {Total};
  \node[note] at (77.5,2) {6 Yes; 4 No; 2 Don't know};
  \node[note] at (131,2) {6 Yes; 4 No; 2 Don't know};
  \node[head] at (79,-10) {The overall counts match exactly.};
  \node[note,font=\scriptsize\sffamily\bfseries] at (79,-16)
    {But the relationship between values and opinions is reversed.};
  \node[note] at (79,-22) {Don't know answers move to the wrong group.};
  \node[note] at (79,-29)
    {Y = yes; N = no; ? = don't know. Matching positions represent the same people.};
  \node[note] at (79,-35)
    {For simplicity, nobody answered Don't know to Question 1.};
\end{tikzpicture}}
\caption{Hypothetical example: Question 1 defines groups; Question 2 gives observed and generated opinions. Equal totals conceal reversed group patterns.}
\label{fig:illustrative-example}
\alttext{Two panels for 12 hypothetical respondents split into two groups of six. Observed and generated answers have the same overall totals, but the generated answers reverse which group mostly supports the policy.}
\end{figure}
\FloatBarrier

\begin{figure}[t]
\centering
\includegraphics[width=\linewidth]{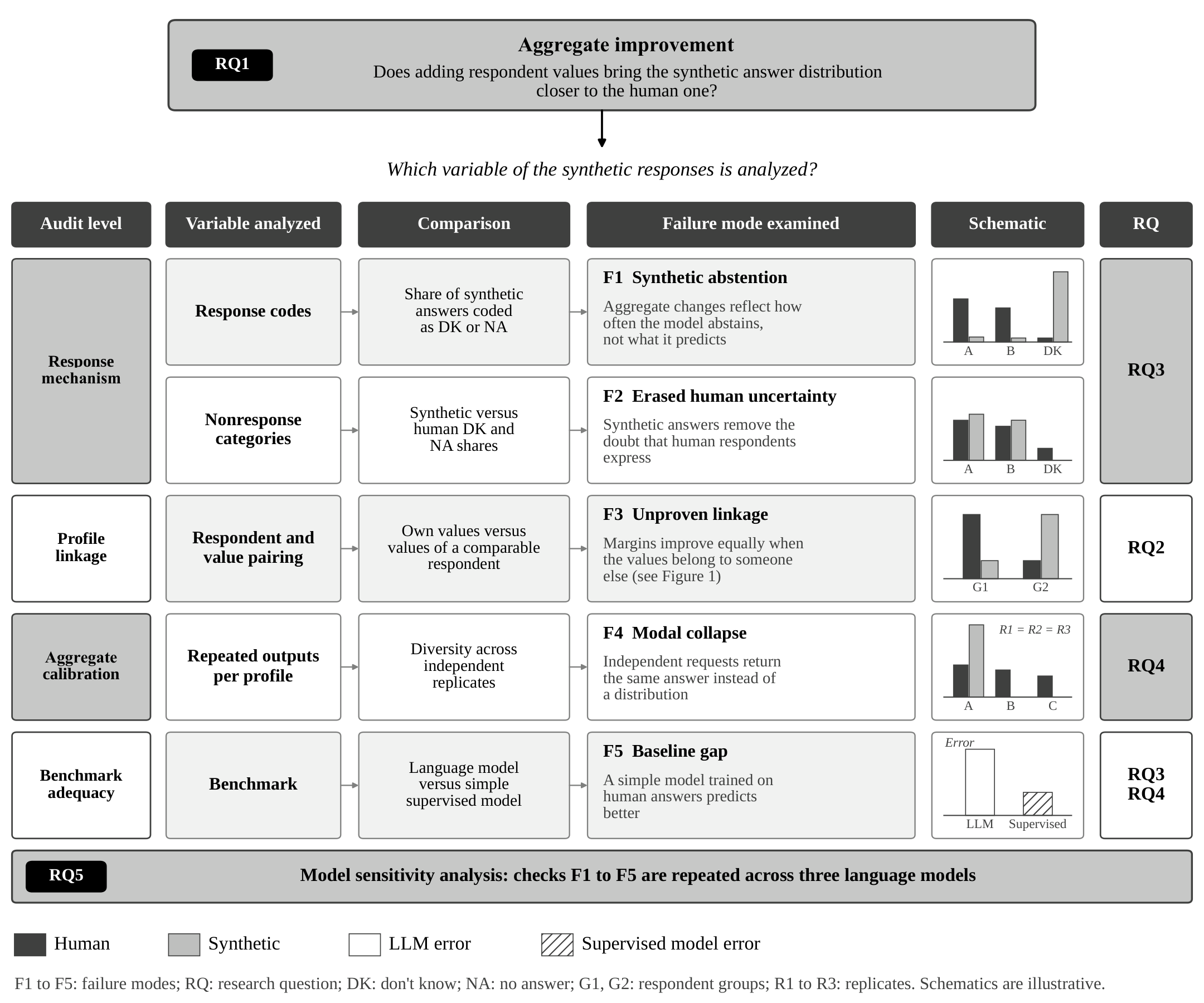}
\caption{Conceptual audit map. A, B, and C are illustrative answer options; G1 and G2 are illustrative respondent groups. Schematics are not study data.}
\label{fig:rq-map}
\alttext{Schematic panels illustrating five failure modes: synthetic abstention, erased uncertainty, wrong respondent linkage, modal collapse across repeated answers, and a gap relative to a supervised baseline. Letters A to C mark illustrative answer options and G1 and G2 illustrative groups.}
\end{figure}

We propose an audit protocol that complements aggregate fidelity with four checks, each aimed at a failure mode in Figure~\ref{fig:rq-map}: inspection of response codes for synthetic abstention (F1) and erased uncertainty (F2), reassignment of value bundles for unproven linkage (F3), diversity across repeated outputs for modal collapse (F4), and comparison with supervised and conventional imputation baselines for the baseline gap (F5). We implemented it in open-source software, SynthAudit \citep{synthaudit2026}, and applied it to profiles from two probability surveys, CEP 91 in Chile and the 2024 US General Social Survey (GSS), using three LLMs: GPT-6 Luna, GPT-6.1 Sol, and GPT-6 Astra \citep{openai2026luna,openai2026sol,openai2026astra}. The study is exploratory: model and GSS item choices used development results, and the findings do not establish cross-cultural validity, unseen-question transfer, or human-data replacement.
\FloatBarrier

\label{sec:research-questions}We address the following research questions:
\begin{description}
\item[RQ1: Aggregate improvement.] Does adding measured individual values to demographics reduce weighted total variation against human answers?
\item[RQ2: Profile linkage (F3).] Does the correct value bundle improve marginal or individual fidelity relative to reassignment among demographically comparable respondents?
\item[RQ3: Response mechanism (F1, F2, F5).] How much do nonresponse categories explain aggregate differences, and does response-aware prompting recover substantive fidelity relative to supervised and imputation baselines?
\item[RQ4: Aggregate calibration (F4, F5).] Do training-derived response margins produce diverse calibrated samples or collapse across profiles and replicates?
\item[RQ5: Model sensitivity (F1--F5).] Which response-code, error, and linkage patterns persist across Luna, Sol, and Astra?
\end{description}

\subsection{Data Sources}\label{sec:data-population}
Both sources are public-use releases of national probability surveys; we did not field any survey.

The CEP 91 survey of the Centro de Estudios P\'ublicos \citep{cep2024,cep2024manual} targeted Chilean residents aged 18 and over in urban and rural areas, excluding three provinces classified as hard to reach; the documentation reports coverage of 97\% of the target population. The stratified multistage design, stratified by region and urban/rural zone, randomly selected blocks, households, and one respondent per household. Interviewers conducted computer-assisted personal interviews in Spanish in respondents' homes between May 31 and July 14, 2024. Of 2,408 sampled persons, 1,478 completed usable interviews, an AAPOR RR1 response rate of 61.4\% as reported by the survey organization, with a reported maximum margin of error of $\pm$2.8 percentage points (design effect 1.2). The public release has 301 sampling clusters and 26 strata; the Kish effective sample size due to weight inequality alone is 852.52. We allocated whole clusters by hash to training, development, and test partitions of 776, 350, and 352 people (164, 68, and 69 clusters), keeping every stratum in training and test, and divided each weight by its partition inclusion probability within stratum. The test Kish size is 186.57, and 17 test strata have a single cluster.

The 2024 GSS cross-section \citep{norc2024gss,norc2024codebook} targets adults aged 18 and over in noninstitutional housing in the United States. It uses an area probability design with subsampling for nonresponse follow-up and a multimode protocol in which sampled addresses were randomly assigned to a web-first or face-to-face-first sequence, with telephone interviews when needed. The baseline sample was fielded from April 3 to December 2, 2024, yielding 3,309 completed interviews from 13,900 sampled lines, an AAPOR RR3 response rate of 44.6\%. We excluded the AmeriSpeak panel oversample and used the recommended \texttt{WTSSNRPS} weight, which adds a nonresponse adjustment to the post-stratification weight. Eligibility required ballots B/C, original form X, a positive weight, observed context fields, and administration of the four original target items. The resulting 1,035 records were partitioned by stratum--PSU pairs into 521 training, 147 development, and 367 test profiles. The development comparisons use the first 24 development profiles sorted by a seeded hash, chosen without consulting target answers: 12 per ballot, 13 in-person, 7 web, 2 phone, and 2 multimode interviews, with a Kish effective size of 15.69. These exercises do not provide population-representative estimates, and the reserved GSS test was never opened.

\section{METHOD}\label{sec:methodology}
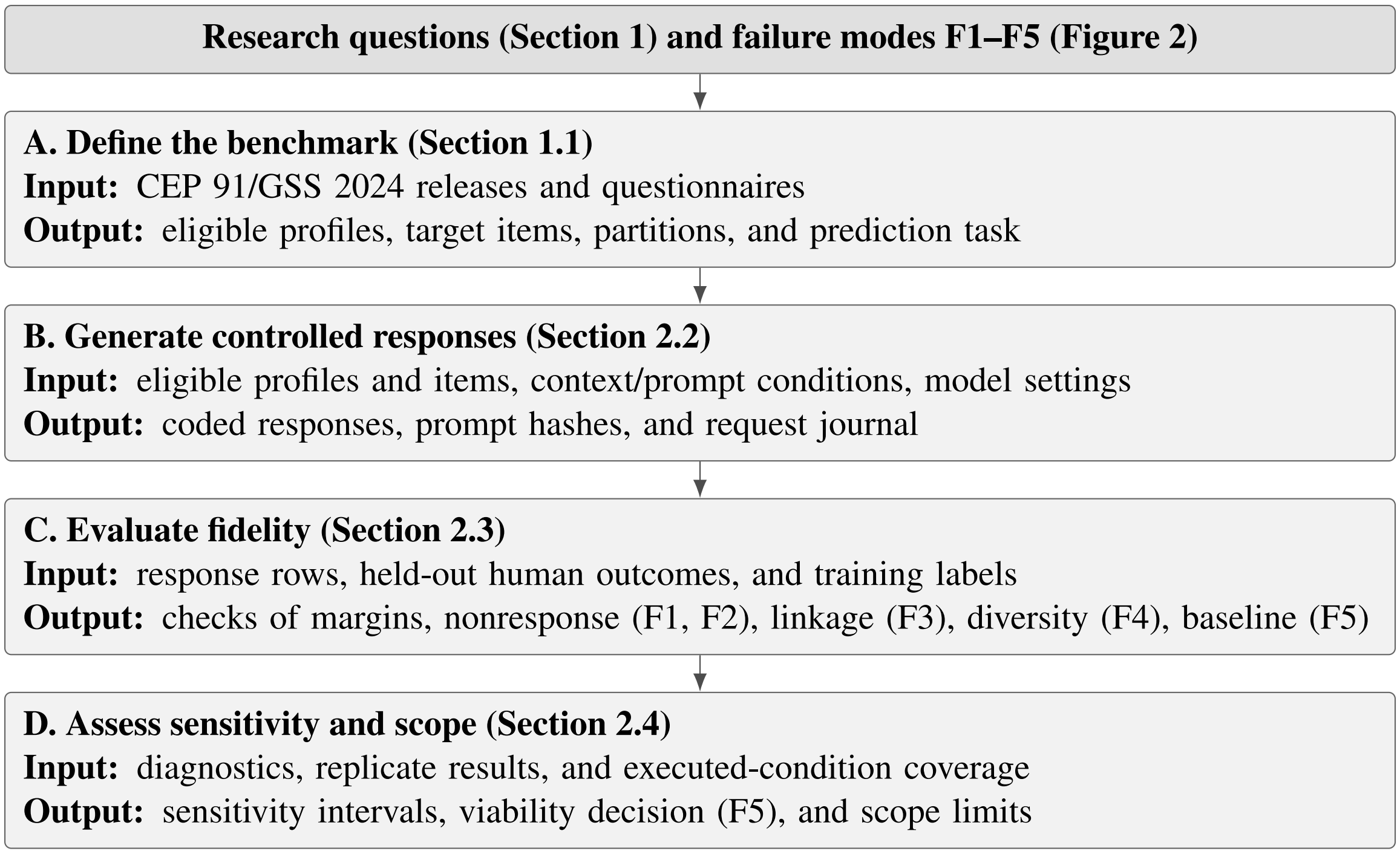
\begin{figure}[t]
\centering
\begin{tikzpicture}[node distance=4mm,
methodbox/.style={draw=black!60,fill=black!5,rounded corners=2pt,text width=148mm,align=left,font=\small,inner sep=2mm},
arr/.style={-{Latex[length=2mm]},draw=black!70}]
\node[methodbox,align=center,fill=black!12] (rqs) {\textbf{Research questions (Section~\ref{sec:research-questions}) and failure modes F1--F5 (Figure~\ref{fig:rq-map})}};
\node[methodbox,below=of rqs] (a) {\textbf{A. Define the benchmark (Section~\ref{sec:data-population})}\\
\textbf{Input:} CEP 91/GSS 2024 releases and questionnaires\\
\textbf{Output:} eligible profiles, target items, partitions, and prediction task};
\node[methodbox,below=of a] (b) {\textbf{B. Generate controlled responses (Section~\ref{sec:generate-responses})}\\
\textbf{Input:} eligible profiles and items, context/prompt conditions, model settings\\
\textbf{Output:} coded responses, prompt hashes, and request journal};
\node[methodbox,below=of b] (c) {\textbf{C. Evaluate fidelity (Section~\ref{sec:evaluation-protocol})}\\
\textbf{Input:} response rows, held-out human outcomes, and training labels\\
\textbf{Output:} checks of margins, nonresponse (F1, F2), linkage (F3), diversity (F4), baseline (F5)};
\node[methodbox,below=of c] (d) {\textbf{D. Assess sensitivity and scope (Section~\ref{sec:sensitivity-scope})}\\
\textbf{Input:} diagnostics, replicate results, and executed-condition coverage\\
\textbf{Output:} sensitivity intervals, viability decision (F5), and scope limits};
\draw[arr] (rqs)--(a);\draw[arr] (a)--(b);\draw[arr] (b)--(c);\draw[arr] (c)--(d);
\end{tikzpicture}
\vspace{3mm}
\caption{Methodological workflow. Human target answers are withheld from generation and used for evaluation; training margins are supplied only in the explicitly supervised calibration track.}
\label{fig:methodology}
\alttext{Four-stage workflow from left to right: define eligible data, generate controlled answers, evaluate fidelity against withheld human answers, and assess sensitivity and scope.}
\end{figure}

This is an exploratory secondary analysis of two public cross-sectional surveys, without public preregistration. Figure~\ref{fig:methodology} summarizes the workflow: human target answers are withheld during generation and used only for evaluation.
\FloatBarrier

\subsection{Profiles and Measures}\label{sec:respondent-model}
Each \emph{profile} contains one respondent's demographics, measured values, partition, and weight. For respondent $i$ with demographics $x_i$, values $z_i$, and item $q_j$, a simulator approximates $\widehat P_\theta(Y_{ij}=k\mid x_i,z_i,q_j)$. Each request returned one sampled category, so category proportions across profiles and replicates estimate the margin. The task is to predict answers of new respondents to known questions; supervised baselines may therefore learn target items from training respondents.

CEP profiles use five demographic variables (sex, age, education, region, urban/rural residence) and three value items (work, obedience to law, and democratic preferences). The four outcomes ask about merit-based selection in demanding public schools, expansion of higher education, recent health-system quality, and concern about private health insurers \citep{cep2024}. GSS profiles use age, sex, and education and two economic value items: support for reducing income differences (\texttt{EQWLTH}) and perceived relative family income (\texttt{FINRELA}). The original GSS outcomes are confidence in education and medicine and spending on education and health. A second, selected family comprises \texttt{HELPPOOR}, \texttt{HELPNOT}, \texttt{NATENRGY}, and \texttt{NATENVIR}, chosen after a human-only screen of 12 candidates (Supplementary Material S1.1). Explicit nonresponse codes remain separate categories in both surveys. The value items are candidate predictors of individual answers, not validated measures of culture.

\subsection{Generation Conditions}\label{sec:generate-responses}
The CEP conditions are demographics (D), demographics plus own values (D+C), demographics plus value bundles reassigned within sex and three age bands (D+C-shuffled), and demographics plus group-level value distributions estimated from training data (Table~\ref{tab:conditions}). Reassignment preserves whole bundles; selected GSS reassignment cells contained two to six donors. A separate GSS condition, D+C+marginal, also supplies weighted training response margins for the known questions and is therefore supervised calibration.

Luna answered the full 352-profile CEP benchmark with five outputs per profile, item, and condition; Sol and Astra repeated a seed-ordered paired subset of 96 profiles. The original Spanish prompt displayed all response codes together and restricted inference to profile information. A post hoc response-aware prompt separated substantive choices from interviewer-only nonresponse codes and changed several instructions together; it was run for D+C and D+C-shuffled with all three models on the 96 profiles. GSS used the 24 development profiles with three outputs per cell, crossing a base and a response-aware English prompt with the conditions in Table~\ref{tab:model-coverage}. Reported cells use identical rendered prompts, verified by hash. Reasoning and output-token settings differed across models (Supplementary Material S1.8). No model weights were trained or fine-tuned.

SynthAudit separates questionnaire preparation, context construction, isolated model requests, and evaluation, so human target answers never enter the execution interface and every input supplied to a model can be inspected (Supplementary Material S1.8). API requests contained selected demographic and value fields, question text, and response options; source files, direct identifiers, and held-out answers remained local.
\begin{table}[t]
\centering\small
\caption{Operative pilot conditions. All share demographic information.}
\label{tab:conditions}
\begin{tabularx}{\textwidth}{lY}
\toprule Condition & Additional information \\
\midrule
D & None. \\
D+C & The respondent's three observed norm/value answers. \\
D+C reassigned & Whole value bundles shifted among profiles within sex and age cells; singleton cells flagged. \\
D+C group & Weighted value distributions estimated from training respondents only. \\
D+C marginal (GSS) & Own values plus weighted target-response margins from training; supervised known-question calibration. \\
\bottomrule
\end{tabularx}
\end{table}

\subsection{Evaluation Metrics and Baselines}\label{sec:evaluation-protocol}
For each item $q$, let $p^H_{qk}$ and $p^S_{qk}$ denote human and generated weighted proportions over the same response categories, with nonresponse kept distinct and invalid outputs as an additional category. The primary metric and contrast are
\begin{equation}
\mathrm{TV}_{q,c}=\frac12\sum_k|p^H_{qk}-p^S_{qk,c}|,
\qquad \Delta=\frac14\sum_{q=1}^{4}(\mathrm{TV}_{q,D+C}-\mathrm{TV}_{q,D}).
\end{equation}
TV is the share of weighted responses that would have to change category for the distributions to match: 0 means identical, 1 disjoint. A negative $\Delta$ means that adding values reduces error (RQ1). The linkage contrast (RQ2) applies the same average to own minus reassigned bundles, for TV and weighted individual agreement; because reassignment keeps value information within demographic cells, only a gain that disappears under reassignment indicates respondent-specific use of values. Item families are never pooled. Each CEP respondent contributes total weight one across its five replicates; replication does not increase the human sample size. Nonresponse shares address F1 and F2, and unanimity of repeated outputs per profile and item addresses F4.

Two sets of comparators address F5. Weighted multinomial logistic regression, fitted on training respondents, gives informed known-item baselines, not zero-shot ones. After the LLM evaluations, we added two conventional item-nonresponse methods: a nearest-neighbour hot-deck that draws one of the ten closest training donors with probability proportional to its weight, and multiple imputation from a weighted multinomial logistic model. Both use an approximate Bayesian bootstrap of the training data before each of 20 imputations \citep{rubin1986}, can impute explicit nonresponse codes, and are evaluated on the same profiles and weights as the LLMs. Before the GSS development run, a local protocol fixed a gate for opening the reserved test: a nonresponse gap of at most five percentage points per item and conditional substantive TV no more than 0.02 above the multinomial baseline. These tolerances are operational, not validity standards.

\subsection{Uncertainty and Sensitivity Analyses}\label{sec:sensitivity-scope}
The Luna CEP benchmark reports paired cluster bootstrap intervals over the 69 test clusters with 2,000 resamples shared across conditions; the three-model comparison resamples the PSUs of its paired subset with the same draws across models. Singleton test strata prevent a within-stratum bootstrap, so these are benchmark sensitivity intervals, not design-valid national inference. The GSS analysis uses 2,000 unstratified resamples of the 24 development profiles and is likewise a stability analysis. A design simulation using no outcomes gives a 95\% half-width of about 7.2 percentage points for a proportion of 0.5 in the CEP test partition before residual clustering, so the study makes no confirmatory claim. The final CEP benchmark excludes incomplete Luna runs with invalid outputs, and model selection for the paired comparison adapted to earlier observations; GSS outputs informed later prompt and condition choices and remain development results.

\section{RESULTS}\label{sec:results}
We answer RQ1--RQ5 in order. Table~\ref{tab:model-coverage} records the executed coverage. The CEP benchmark has 28,160 valid Luna responses (352 profiles, four items, four conditions, five replicates); Sol and Astra each supplied 7,680 original-prompt responses on the 96-profile subset, and the revised-prompt cells contain 11,520 responses across the three models. Supplementary Material S1.6 documents exclusions, token usage, and costs.
\begin{table}[t]
\centering\small
\caption{Executed model coverage. Counts denote human profiles; repeated outputs do not add human observations.}
\label{tab:model-coverage}
\begin{tabularx}{\textwidth}{Ylll}
\toprule Benchmark & Luna & Sol & Astra \\
\midrule
CEP original items, base prompt & 352 & 96 paired & 96 paired \\
CEP original items, response-aware D+C/shuffled & 96 & 96 & 96 \\
GSS original items, base/response-aware & 24, both & 24, both & 24, both \\
GSS original items, training margins & 24 & 24 & 24 \\
GSS selected items, base/response-aware D/D+C/shuffled & 24 & 24 & 24 \\
\bottomrule
\end{tabularx}
\end{table}

\subsection{RQ1: Aggregate Improvement}\label{sec:results-rq1}
In the full original-prompt Luna CEP benchmark, mean TV was 0.9795 under D and 0.8384 under D+C, a contrast of $-0.1410$ with paired PSU-bootstrap sensitivity interval $[-0.1586,-0.1224]$. TV of 0.8384 remains a large error. Under D+C, item TVs were 0.8832 and 0.5080 for education and 0.9881 and 0.9745 for health, and weighted individual agreement was 4.1\%, 28.0\%, 1.1\%, and 1.4\%. Lower aggregate error therefore coexisted with poor individual prediction. Group-level value context obtained TV 0.7115.

On the paired 96-profile subset, Luna's TV fell from 0.9815 to 0.8367, whereas Sol's rose from 0.9937 to 0.9940 and Astra remained at 0.9940 (Table~\ref{tab:model-comparison}). The Luna--Sol difference in contrasts was $0.1451$ $[0.1119,0.1731]$; because the comparison followed observation of Luna's results, it is not a confirmatory superiority test.
\begin{table}[t]
\centering\small
\caption{Original-prompt CEP 91 comparison: 96 profiles, 50 PSUs, four items and five outputs per cell. Luna is reanalyzed on exactly the profiles used with Sol and Astra. TV is the equal-item mean of weighted total variation; nonresponse is the equal-item mean share of codes $-8$ and $-9$; agreement is the equal-item mean weighted individual agreement.}
\label{tab:model-comparison}
\begin{tabular}{llrrr}
\toprule
Model & Context & TV & Nonresponse & Agreement \\
\midrule
Luna & D & 0.9815 & 0.9909 & 0.0072 \\
Luna & D+C & 0.8367 & 0.8460 & 0.0807 \\
Luna & D+C-shuffled & 0.8284 & 0.8378 & 0.0859 \\
Luna & D+C-group & 0.7019 & 0.4383 & 0.2322 \\
\midrule
Sol & D & 0.9937 & 1.0000 & 0.0060 \\
Sol & D+C & 0.9940 & 1.0000 & 0.0060 \\
Sol & D+C-shuffled & 0.9940 & 1.0000 & 0.0060 \\
Sol & D+C-group & 0.9940 & 1.0000 & 0.0060 \\
\midrule
Astra & D & 0.9940 & 1.0000 & 0.0060 \\
Astra & D+C & 0.9940 & 1.0000 & 0.0060 \\
Astra & D+C-shuffled & 0.9940 & 1.0000 & 0.0060 \\
Astra & D+C-group & 0.9940 & 1.0000 & 0.0060 \\
\bottomrule
\end{tabular}
\end{table}

\FloatBarrier

With the response-aware GSS prompt, TV on the original items decreased from 0.403 under D to 0.357, 0.356, and 0.354 under D+C for Luna, Sol, and Astra (Table~\ref{tab:gss-development}), and on the selected items from 0.508 to 0.443, 0.448 to 0.362, and 0.440 to 0.346 (Table~\ref{tab:gss-extension}). Adding measured values thus reduced marginal TV in Luna's original CEP run and in all response-aware GSS comparisons, but not for original-prompt Sol or Astra in CEP. The benefit is configuration-specific.
\begin{table}[t]
\centering\small
\caption{Four GSS 2024 items chosen from 12 candidates through a human-only training/development screen, evaluated on the same 24 development profiles. Each model--prompt--context cell has 288 valid outputs: four items, 24 profiles, and three replicates. TV and agreement are survey-weighted equal-item means. Nonresponse combines DK, REFUSED, and NA. The supervised comparator uses separate training respondents.}
\label{tab:gss-extension}
\begin{tabular}{lllrrr}
\toprule
Model & Prompt & Context & TV & Agreement & Nonresponse \\
\midrule
Luna & Base & D & 0.979 & 0.005 & 1.000 \\
Luna & Base & D+C & 0.848 & 0.098 & 0.843 \\
Luna & Base & D+C-shuffled & 0.827 & 0.056 & 0.775 \\
Luna & Response-aware & D & 0.508 & 0.383 & 0.000 \\
Luna & Response-aware & D+C & 0.443 & 0.342 & 0.000 \\
Luna & Response-aware & D+C-shuffled & 0.450 & 0.304 & 0.000 \\
\midrule
Sol & Base & D & 0.995 & 0.005 & 1.000 \\
Sol & Base & D+C & 0.810 & 0.113 & 0.720 \\
Sol & Base & D+C-shuffled & 0.790 & 0.082 & 0.694 \\
Sol & Response-aware & D & 0.448 & 0.315 & 0.000 \\
Sol & Response-aware & D+C & 0.362 & 0.424 & 0.000 \\
Sol & Response-aware & D+C-shuffled & 0.396 & 0.295 & 0.000 \\
\midrule
Astra & Base & D & 0.995 & 0.005 & 1.000 \\
Astra & Base & D+C & 0.742 & 0.139 & 0.602 \\
Astra & Base & D+C-shuffled & 0.710 & 0.092 & 0.563 \\
Astra & Response-aware & D & 0.440 & 0.308 & 0.000 \\
Astra & Response-aware & D+C & 0.346 & 0.414 & 0.000 \\
Astra & Response-aware & D+C-shuffled & 0.391 & 0.290 & 0.000 \\
\midrule
Supervised & Multinomial & D & 0.162 & --- & --- \\
Supervised & Multinomial & D+C & 0.178 & --- & --- \\
\bottomrule
\end{tabular}
\end{table}

\FloatBarrier

\subsection{RQ2: Profile Linkage}\label{sec:results-rq2}
In the full original-prompt Luna CEP benchmark, own-value and reassigned-value TVs were 0.8384 and 0.8397. With the revised prompt on the common 96 profiles, own versus reassigned TV was 0.6055 versus 0.5998 for Luna, 0.6174 versus 0.6097 for Sol, and 0.6174 versus 0.6210 for Astra (Table~\ref{tab:cep-three-model-extension}). The own-minus-reassigned contrasts of $0.0057$, $0.0078$, and $-0.0036$ had sensitivity intervals $[-0.0135,0.0174]$, $[-0.0148,0.0268]$, and $[-0.0130,0.0007]$; all include zero.
\begin{table}[t]
\centering\small
\caption{Post hoc CEP 91 comparison on the same 96 profiles (50 PSUs), four items, and five outputs per profile--item--condition. TV is the equal-item mean of survey-weighted total variation from human response distributions; lower is closer. Agreement columns give weighted individual agreement under own and reassigned values. NR combines codes $-8$ and $-9$. Intervals are paired, unstratified PSU-bootstrap sensitivity intervals for own-minus-reassigned TV, not national confidence intervals.}
\label{tab:cep-three-model-extension}
\begin{tabular}{lrrrrrl}
\toprule
Model & Own TV & Reassigned TV & Own agr. & Reassigned agr. & NR & TV contrast interval \\
\midrule
Luna & 0.6055 & 0.5998 & 0.3425 & 0.3389 & 0\% & $[-0.0135,0.0174]$ \\
Sol & 0.6174 & 0.6097 & 0.3434 & 0.3389 & 0\% & $[-0.0148,0.0268]$ \\
Astra & 0.6174 & 0.6210 & 0.3383 & 0.3403 & 0\% & $[-0.0130,0.0007]$ \\
\bottomrule
\end{tabular}
\end{table}

\FloatBarrier

\begin{figure}[t]
\centering
\begin{tikzpicture}
\begin{groupplot}[group style={group size=2 by 1,horizontal sep=1.7cm},width=0.44\textwidth,height=5.1cm,ymin=0.55,ymax=3.45,ytick={1,2,3},yticklabels={Luna,Sol,Astra},yticklabel style={font=\small},tick label style={font=\scriptsize},title style={font=\small},grid=major,grid style={black!12}]
\nextgroupplot[title={Marginal TV: own minus reassigned},xmin=-0.22,xmax=0.13,xtick={-0.2,-0.1,0,0.1},xlabel={TV contrast},xlabel style={font=\small}]
\addplot[black!55,densely dashed] coordinates {(0,0.55) (0,3.45)};
\addplot[black,thick] coordinates {(-0.14525387639129467,1) (0.07604032048611664,1)};
\addplot[only marks,mark=*,mark size=2pt,black] coordinates {(-0.006440794486272938,1)};
\addplot[black,thick] coordinates {(-0.18914154554363155,2) (0.10059452669383728,2)};
\addplot[only marks,mark=*,mark size=2pt,black] coordinates {(-0.0336459968679616,2)};
\addplot[black,thick] coordinates {(-0.19534736624538285,3) (0.08582656857854998,3)};
\addplot[only marks,mark=*,mark size=2pt,black] coordinates {(-0.04519601232106407,3)};
\nextgroupplot[title={Weighted individual agreement},xmin=0.25,xmax=0.46,xtick={0.25,0.30,0.35,0.40,0.45},xlabel={Agreement},xlabel style={font=\small}]
\addplot[black!55,thick] coordinates {(0.3038022396381743,1) (0.34151046454886175,1)};
\addplot[only marks,mark=*,mark size=2pt,black] coordinates {(0.34151046454886175,1)};
\addplot[only marks,mark=o,mark size=2pt,black] coordinates {(0.3038022396381743,1)};
\addplot[black!55,thick] coordinates {(0.29475464292162246,2) (0.4236185516394353,2)};
\addplot[only marks,mark=*,mark size=2pt,black] coordinates {(0.4236185516394353,2)};
\addplot[only marks,mark=o,mark size=2pt,black] coordinates {(0.29475464292162246,2)};
\addplot[black!55,thick] coordinates {(0.29000789094155577,3) (0.4135088168332865,3)};
\addplot[only marks,mark=*,mark size=2pt,black] coordinates {(0.4135088168332865,3)};
\addplot[only marks,mark=o,mark size=2pt,black] coordinates {(0.29000789094155577,3)};
\end{groupplot}
\end{tikzpicture}
\caption{Response-aware GSS linkage contrast on 24 development profiles and four selected items. Left: own-minus-reassigned weighted TV with paired profile-resampling sensitivity intervals. Right: weighted individual agreement (filled: own; open: reassigned).}
\label{fig:gss-linkage-contrast}
\alttext{Left panel: dot-and-interval plot of own-minus-reassigned total variation for three models; all intervals cross zero. Right panel: individual agreement for own and reassigned values, slightly higher for own values in all three models.}
\end{figure}
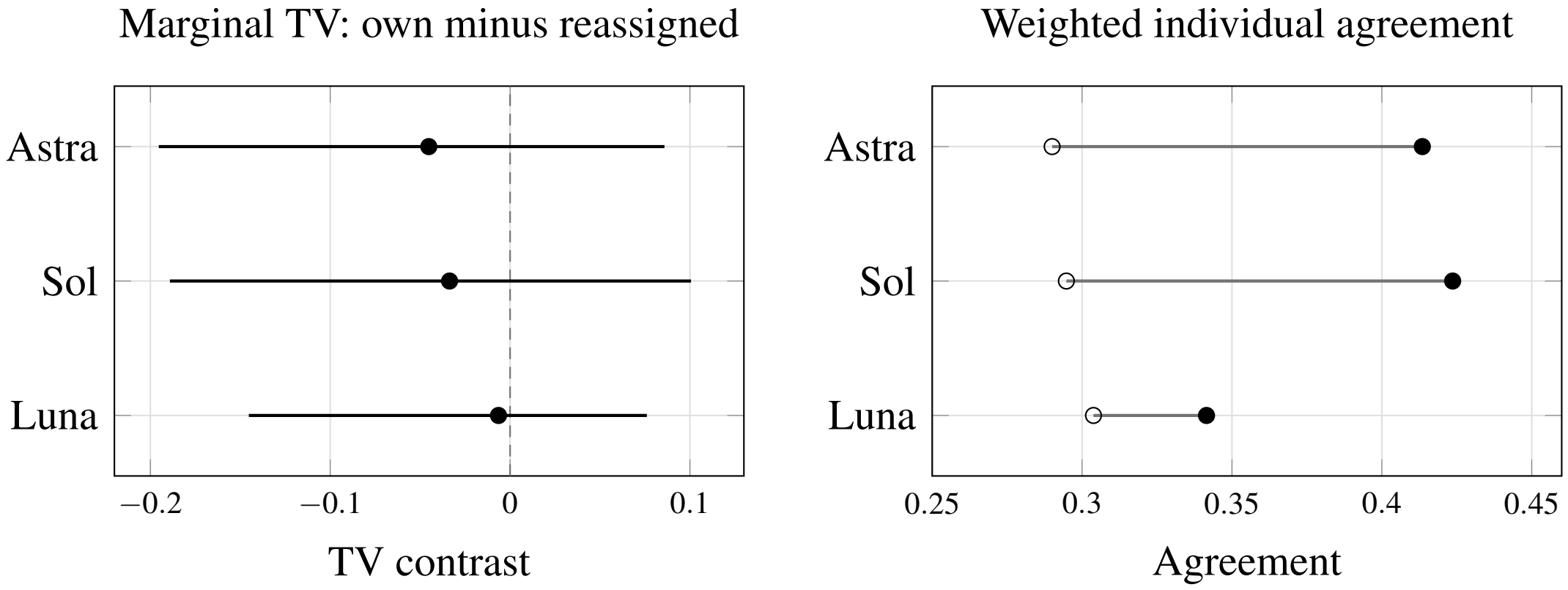

For the original GSS items, a human-only check on the 147 development profiles found no value-field benefit: mean log loss rose from 0.849 under D to 0.879 under D+C. Weak LLM gains on those items therefore cannot diagnose a linkage failure. The selected family was chosen, before LLM evaluation, because a fixed weighted multinomial predictor showed positive human D-minus-D+C log-loss gains (0.128, 0.150, 0.062, and 0.027). On these items, own values lowered response-aware TV and raised individual agreement for all three models (Table~\ref{tab:gss-extension}; Figure~\ref{fig:gss-linkage-contrast}). The own-minus-reassigned TV contrasts were $-0.0064$, $-0.0336$, and $-0.0452$ for Luna, Sol, and Astra, but their profile-resampling intervals, $[-0.145,0.076]$, $[-0.189,0.101]$, and $[-0.195,0.086]$, all include zero. Under the base prompt, nonresponse-heavy margins obscured person-level behavior.
\FloatBarrier

Correct value linkage therefore did not establish a consistent benefit: CEP contrasts were small under both prompts, and the favorable GSS direction rests on development-selected items with intervals that include zero.

\subsection{RQ3: Response Mechanism}\label{sec:results-rq3}
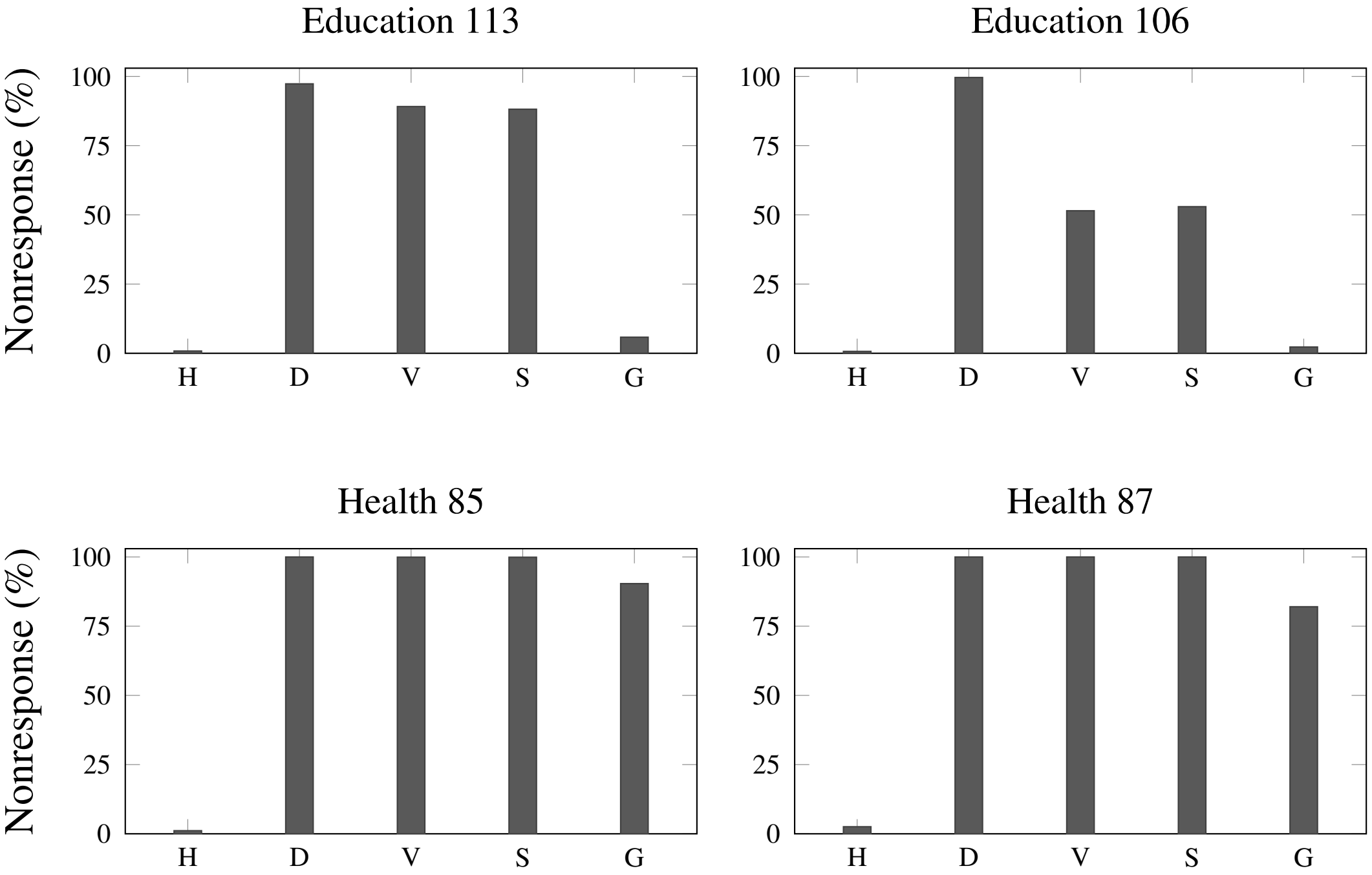
\begin{figure}[t]
\centering
\begin{tikzpicture}
\begin{groupplot}[group style={group size=2 by 2,horizontal sep=1.0cm,vertical sep=2.0cm},width=0.45\textwidth,height=4.5cm,ymin=0,ymax=1.03,ytick={0,0.25,0.5,0.75,1},yticklabels={0,25,50,75,100},symbolic x coords={Human,D,{D+C},Shuffled,Group},xtick=data,xticklabels={H,D,V,S,G},xticklabel style={font=\scriptsize},tick label style={font=\scriptsize},title style={font=\small},enlarge x limits=0.14]
\nextgroupplot[title={Education 113},ylabel={Nonresponse (\%)}]
\addplot+[ybar,bar width=8pt,fill=black!65,draw=black!75,mark=none] coordinates {(Human,0.008107542854742408) (D,0.9733189497479784) ({D+C},0.8913006138384931) (Shuffled,0.8816544275605249) (Group,0.05817362766587347)};
\nextgroupplot[title={Education 106}]
\addplot+[ybar,bar width=8pt,fill=black!65,draw=black!75,mark=none] coordinates {(Human,0.006848110281436576) (D,0.9962403664722791) ({D+C},0.5148406658960992) (Shuffled,0.5296342457163816) (Group,0.022686770695123825)};
\nextgroupplot[title={Health 85},ylabel={Nonresponse (\%)}]
\addplot+[ybar,bar width=8pt,fill=black!65,draw=black!75,mark=none] coordinates {(Human,0.011204582729029196) (D,1.0) ({D+C},0.9993091334671705) (Shuffled,0.9990787471958563) (Group,0.9037832374701106)};
\nextgroupplot[title={Health 87}]
\addplot+[ybar,bar width=8pt,fill=black!65,draw=black!75,mark=none] coordinates {(Human,0.025517963614095668) (D,1.0) ({D+C},1.0) (Shuffled,1.0) (Group,0.8202577516128897)};
\end{groupplot}
\end{tikzpicture}
\caption{CEP 91 Luna nonresponse (codes $-8$ and $-9$) under the original prompt, weighted across 352 human profiles and five synthetic replicates. H = human responses; D = demographics; V = demographics plus own values; S = reassigned values; G = group-level value distributions. Complements are substantive answers.}
\label{fig:cep-response-composition}
\alttext{Stacked bars of nonresponse shares by item and context condition. Human nonresponse is below 3 percent, while generated answers are mostly nonresponse, reaching nearly all health answers with own values.}
\end{figure}

The CEP questionnaire marks $-8$ (``don't know'') and $-9$ (``no answer'') as alternatives not to be read aloud, but the original prompt displayed them and the validator accepted them. Luna chose them for most responses, including virtually all health answers under D+C, while human nonresponse was below 3\% per item (Figure~\ref{fig:cep-response-composition}). Sol and Astra chose nonresponse in all 7,680 original-prompt outputs each. Much of the original-prompt TV therefore reflected abstention rather than opinion prediction.
\FloatBarrier

The revised CEP prompt lowered own-value TV on the 96 profiles from 0.8367 to 0.6055 for Luna and from 0.9940 to 0.6174 for both Sol and Astra, and produced zero synthetic nonresponse, whereas weighted human nonresponse ranged from 0\% to 1.99\% across items. In GSS, the response-aware prompt lowered D+C TV on the original items from 0.964 to 0.357 for Luna and from 1.000 to 0.356 and 0.354 for Sol and Astra. On the selected items, the base prompt left nonresponse shares of 84.3\%, 72.0\%, and 60.2\% under D+C, and the response-aware prompt eliminated nonresponse although the human reference had weighted DK and NA shares of 0.5\% and 4.0\%. Removing abstention thus replaced one distributional mismatch with another.
\begin{table}[t]
\centering\small
\caption{Exploratory GSS 2024 original-item results for the same 24 development profiles. Values are equal-item means; the human reference had no DK/NA responses. Matching prompt text means identical rendered text within each condition; reasoning effort and output limits differed by model. The multinomial baseline is supervised and trained on 521 separate profiles.}
\label{tab:gss-development}
\begin{tabular}{lllrrrr}
\toprule
Model & Prompt & Condition & TV & DK & NA & Substantive mass \\
\midrule
Luna & Base & D & 1.000 & 0.916 & 0.084 & 0.000 \\
Luna & Base & D+C & 0.964 & 0.964 & 0.000 & 0.036 \\
Luna & Response-aware & D & 0.403 & 0.000 & 0.000 & 1.000 \\
Luna & Response-aware & D+C & 0.357 & 0.000 & 0.000 & 1.000 \\
Sol & Base & D & 1.000 & 1.000 & 0.000 & 0.000 \\
Sol & Base & D+C & 1.000 & 1.000 & 0.000 & 0.000 \\
Sol & Response-aware & D & 0.403 & 0.000 & 0.000 & 1.000 \\
Sol & Response-aware & D+C & 0.356 & 0.000 & 0.000 & 1.000 \\
Astra & Base & D & 1.000 & 1.000 & 0.000 & 0.000 \\
Astra & Base & D+C & 1.000 & 1.000 & 0.000 & 0.000 \\
Astra & Response-aware & D & 0.403 & 0.000 & 0.000 & 1.000 \\
Astra & Response-aware & D+C & 0.354 & 0.000 & 0.000 & 1.000 \\
Luna & Training-margin & D+C+marginal & 0.403 & 0.000 & 0.000 & 1.000 \\
Sol & Training-margin & D+C+marginal & 0.370 & 0.000 & 0.000 & 1.000 \\
Astra & Training-margin & D+C+marginal & 0.376 & 0.000 & 0.000 & 1.000 \\
Supervised & Multinomial & D & 0.120 & --- & --- & 0.996 \\
Supervised & Multinomial & D+C & 0.112 & --- & --- & 0.996 \\
\bottomrule
\end{tabular}
\\[2pt]\parbox{0.92\textwidth}{\footnotesize D denotes demographics; D+C adds the study's context fields. D+C+marginal additionally provides weighted response margins from the training split for known questions and is therefore supervised, not zero-shot. TV is total variation from the human reference. DK and NA are the synthetic shares for ``don't know'' and ``no answer''. The supervised baseline predicts 0.004 total nonresponse; this summary does not allocate it between DK and NA, shown as dashes. Replicates do not increase the human sample size.}
\end{table}

\FloatBarrier

Both baseline families outperformed every LLM configuration. The supervised multinomial model obtained D+C TV 0.112 on the original GSS items, and all three models exceeded the 0.02 substantive-TV tolerance. Conventional imputation shows the size of the gap (Table~\ref{tab:imputation-baselines}). On the 352-profile CEP benchmark, multiple imputation with D+C obtained TV 0.072 and hot-deck 0.089, against 0.8384 for Luna's original prompt and 0.6055 to 0.6174 for the revised prompts on the 96-profile subset; both imputed nonresponse at 1.2\% to 1.4\%, close to the human 1.3\%. On the GSS development profiles, imputation obtained TV 0.110 to 0.124 on the original items and 0.186 to 0.190 on the selected items, against 0.354 to 0.357 and 0.346 to 0.443 for response-aware prompts. Individual agreement was of similar magnitude: 0.337 to 0.344 for CEP imputations versus 0.338 to 0.343 for revised-prompt models, and 0.333 to 0.353 versus 0.342 to 0.424 on selected GSS items. Random draws from a predictive distribution lower exact agreement by design, so the models' higher agreement in some cells reflects near-modal answers rather than better calibration (RQ4).
\begin{table}[t]
\centering\small
\caption{Conventional imputation comparators, added post hoc, evaluated on the same human profiles and weights as the LLM comparisons. Each method produces 20 imputations per missing answer from training respondents only. TV pools the 20 imputations; agreement is the mean weighted share of exact matches per imputation; nonresponse combines DK, NA, and REFUSED (codes $-8$ and $-9$ in CEP). Unanimity is the share of profile--item cells in which the first five (CEP) or three (GSS) imputations coincide, matching the number of LLM replicates.}
\label{tab:imputation-baselines}
\resizebox{\linewidth}{!}{%
\begin{tabular}{llrrrrrr}
\toprule
 & & \multicolumn{2}{c}{TV} & \multicolumn{4}{c}{D+C} \\
\cmidrule(lr){3-4}\cmidrule(lr){5-8}
Comparison & Method & D & D+C & Agreement & Imputed NR & Human NR & Unanimity \\
\midrule
CEP 91 (352 test profiles) & ABB nearest-neighbour hot-deck & 0.086 & 0.089 & 0.337 & 0.014 & 0.013 & 0.085 \\
CEP 91 (352 test profiles) & ABB multinomial MI & 0.072 & 0.072 & 0.344 & 0.012 & 0.013 & 0.084 \\
\midrule
GSS original items (24) & ABB nearest-neighbour hot-deck & 0.126 & 0.110 & 0.467 & 0.012 & 0.000 & 0.427 \\
GSS original items (24) & ABB multinomial MI & 0.098 & 0.124 & 0.505 & 0.009 & 0.000 & 0.354 \\
\midrule
GSS selected items (24) & ABB nearest-neighbour hot-deck & 0.190 & 0.186 & 0.353 & 0.025 & 0.045 & 0.271 \\
GSS selected items (24) & ABB multinomial MI & 0.171 & 0.190 & 0.333 & 0.013 & 0.045 & 0.188 \\
\bottomrule
\end{tabular}}
\\[2pt]\parbox{0.92\textwidth}{\footnotesize ABB = approximate Bayesian bootstrap of the training donors or training sample before each imputation; MI = multiple imputation; NR = nonresponse share. Hot-deck draws one of the ten nearest training donors with probability proportional to its survey weight. Equal-item means within each item family.}
\end{table}

\FloatBarrier

Nonresponse therefore explains a substantial part of the original-prompt differences. Revised prompts elicited substantive answers but not substantive fidelity: their errors were about two to nine times those of hot-deck and multiple imputation, and zero synthetic nonresponse missed human nonresponse.

\subsection{RQ4: Aggregate Calibration}\label{sec:results-rq4}
We supplied each model with weighted response margins from the 521 GSS training profiles for the four original items, together with D+C, without individual training answers or development labels. Training-margin TV was 0.403 for Luna, 0.370 for Sol, and 0.376 for Astra (Table~\ref{tab:gss-development}), above the multinomial baseline's conditional TV of 0.110 by 0.293, 0.260, and 0.266 and no better than the response-aware D+C results of 0.357, 0.356, and 0.354. No calibrated run produced DK or NA.

All three replicates agreed in 100\% of Luna profile--item cells, 97.9\% for Sol, and 99.0\% for Astra, whereas the first three multiple imputations coincided in 35.4\% of the same cells and the first three hot-deck imputations in 42.7\% (Table~\ref{tab:imputation-baselines}). Independent requests therefore rarely sampled the supplied distributions. Training-derived margins did not yield diverse calibrated samples in any model, and neither prompt met the gate for opening the reserved GSS test. The result concerns known questions, not unseen-question calibration.

\subsection{RQ5: Model Sensitivity}\label{sec:results-rq5}
The failure patterns were shared across models more than they were model-specific. Under the original CEP prompt, Luna produced mostly nonresponse and Sol and Astra only nonresponse (Table~\ref{tab:model-comparison}); with the revised prompt, all three produced zero nonresponse, own-value TV between 0.6055 and 0.6174, agreement between 0.3383 and 0.3434, and linkage intervals that included zero (Table~\ref{tab:cep-three-model-extension}). On the original GSS items, response-aware D+C TVs were 0.357, 0.356, and 0.354, and base-prompt Sol and Astra returned only nonresponse. On the selected items, Astra's response-aware own-value TV was 0.016 below Sol's, with sensitivity interval $[-0.036,0.006]$; both models selected one category across all three repeats for 91 of 96 profile--item pairs (94.8\%), and all three models exceeded the supervised comparator's D+C TV of 0.178 (Table~\ref{tab:gss-extension}). Training margins produced concentrated answers in all three models (RQ4).

Model aliases, differing reasoning settings (none and 64 output tokens for Luna; low reasoning and 256 tokens for Sol and Astra), adaptive selection, and a single provider prevent attributing these contrasts to model weights or ranking the models.

\section{DISCUSSION}\label{sec:discussion}
Across the five research questions, closer answer distributions did not establish respondent fidelity. Adding measured values lowered marginal error in some configurations, but reassigning those values among comparable respondents left the error almost unchanged, so the gain cannot be attributed to respondent-specific prediction. This is the situation of the hypothetical example in Figure~\ref{fig:illustrative-example}: an analysis of relationships between values and opinions could be built on answers that are not linked to the right people.

The GSS results add a precondition for linkage tests. On the original items, the two value fields did not improve a human-trained model either, so a weak LLM linkage contrast there says nothing about the model. On the selected items, where the human data showed predictive signal, own values pointed in the expected direction for all three models, but the intervals included zero and the items were chosen during development. A linkage audit is therefore informative only after the covariates have been shown to predict the target in human data.

The response-code results separate abstention from substantive error. The original CEP prompt displayed interviewer-only codes, and all three models used them far more often than people did; the revised prompts removed nonresponse entirely, including where human respondents had used it. Both directions distort the distribution, and the change came from prompt wording rather than from respondent information. Because the revisions bundled several changes, we cannot attribute the shift to one clause, but the sensitivity itself is a finding: a valid response code is not a valid answer.

The calibration and baseline results point to the same limitation from another side. When given training margins, the models still returned nearly identical answers across independent requests, whereas hot-deck and multiple imputation varied across draws as a predictive distribution should. Conventional imputation also reproduced human nonresponse rates and reached errors two to nine times smaller than the LLM configurations. In total survey error terms \citep{nasem2022}, the generated answers add a measurement-like error that depends on instrument presentation, and a variance that is too small to propagate uncertainty.

For survey practitioners, the findings translate into four checks before generated answers are used to fill item nonresponse or to analyze relationships between opinions and respondent characteristics. First, response codes should be tabulated separately against the human rates. Second, a reassignment control should test whether individual inputs are used at all. Third, generated answers should be compared with hot-deck or multiple imputation fitted to the same training data, as is standard for imputation \citep{holtdirk2026}. Fourth, repeated draws for the same respondent should vary when the target is a distribution; near-unanimous replicates indicate that the procedure cannot support multiple-imputation inference.

\subsection{Limitations and Future Directions}
The evidence is exploratory. The 352-profile CEP benchmark covers Luna only; the three-model comparison uses 96 CEP and 24 GSS development profiles, with adaptive selection of models, GSS items, and conditions after earlier results, which may inflate the favorable GSS direction. The reserved GSS test remains unopened. CEP resampling does not fully reproduce the sampling design, and GSS resampling cannot repair a small selected sample. Four fixed items per family cannot represent all questions, and the imputation comparators were added after the LLM runs.

The model contrasts are also limited. One provider, model aliases without immutable snapshots, and differing reasoning settings prevent attributing differences to model weights. Opaque pretraining prevents excluding prior exposure to public questions; studies of experimental effects have addressed retrieval with unpublished studies \citep{ashokkumar2026}, and comparable unseen-question claims for survey items need new human benchmarks.

Short value bundles are not validated measures of culture. Instrument wording, response-code visibility, coverage, weights, nonresponse, period, country, language, and mode vary together across CEP and GSS, precluding identification of a cultural effect. Record-level contexts and outputs remain local because provider-specific processing and redistribution conditions are not settled by public availability of the source data.

A confirmatory study should use new human evidence, independently selected items, larger samples, design-compatible variance estimation for imputed estimates, comparators specified in advance, and an analysis fixed before a fresh test is opened. Comparisons across independent providers and controlled prompt experiments could isolate the effects of language, response-code presentation, and instructions.

In conclusion, our experiments found partial reductions in aggregate error, prompt-sensitive nonresponse, concentrated repeated answers, and uncertain person--value linkage, while conventional imputation performed far better on the same profiles. A lower marginal error therefore needs separate checks of response behavior, linkage, baselines, and diversity before generated answers inform survey estimates.

\section*{SUPPLEMENTARY MATERIALS}
Supplementary Material S1 (blinded) contains the human-only screen of 12 GSS candidate items (S1.1), item-level aggregate diagnostics (S1.2--S1.4), the exact prompt templates (S1.5), exclusions, token usage, and costs (S1.6), a map from each table and figure to its aggregate artifact (S1.7), and software import rules and execution settings (S1.8). The aggregate CSV files are supplied with it.

\section*{DATA AVAILABILITY}
The CEP 91 and GSS 2024 source data are publicly available from their providers \citep{cep2024,norc2024gss}. Analytic profiles, respondent-linked prompts, response rows, and request journals are not redistributed, because the source documentation does not settle redistribution of derived records or their transfer to external model providers. The open-source software release includes fictional fixtures \citep{synthaudit2026}, and a replication repository provides aggregate summaries \citep{syntheticSurveysTool2026}; both are withheld from this version for blinded review and will be linked on publication. Supplementary Material S1 provides item-level aggregates and an artifact map. Readers can inspect aggregates and run the software on eligible data, but cannot fully regenerate reported results from public files alone.

\bibliographystyle{chicago}
\bibliography{references}
\end{document}